%% file: main.tex
\PassOptionsToPackage{table}{xcolor}

\documentclass[11pt]{article}

\usepackage[final]{acl}

\usepackage{times}
\usepackage{latexsym}
\usepackage[T1]{fontenc}
\usepackage[utf8]{inputenc}
\usepackage{microtype}
\usepackage{soul}
\sethlcolor{yellow}
\usepackage{graphicx}

\usepackage{amsmath,amssymb,amsfonts}
\usepackage{bm}
\usepackage{mathtools}
\usepackage{booktabs}
\usepackage{multirow}
\usepackage{array}
\usepackage[normalem]{ulem} 
\usepackage{tikz}
\usetikzlibrary{arrows.meta,positioning,shapes.geometric,fit,backgrounds}
\usepackage{enumitem}

\newcommand{\piref}{\pi_{\mathrm{ref}}}

\newcommand{\SCR}{\mathrm{SCR}}
\newcommand{\WCS}{\mathrm{WCS}}
\newcommand{\FR}{\mathrm{FR}}

\title{MedScope: Structured Clinical Optimization through Preference Estimation}
\author{
  \textbf{Ali Karkehabadi\textsuperscript{1,*}},
  \textbf{Jamshid Hassanpour\textsuperscript{2,*}},
  \textbf{Rayhaneh Shabani Nia\textsuperscript{1,*}}
  \\
  \textbf{Houman Homayoun\textsuperscript{1}},
  \textbf{Avesta Sasan\textsuperscript{1}}
  \\
  \\
  \textsuperscript{1}University of California, Davis, USA
  \\
  \textsuperscript{2}Georgia Institute of Technology, USA
  \\
  \small\texttt{\{akarkehabadi,rshabaninia,hhomayoun,asasan\}@ucdavis.edu}
  \\
  \small\texttt{jamshid@gatech.edu}
  \\
  \small\textsuperscript{*}Equal contribution.
}

\begin{document}
\maketitle

\input{sections/abstract}

\input{sections/introduction}
\input{sections/related_works}
\input{sections/methodology}
\input{sections/experiments}
\input{sections/results}
\input{sections/discussion}

\section*{Limitations}
\input{sections/limitations}

\section*{Ethical Considerations}
\input{sections/ethics}

\bibliography{custom}
\clearpage
\appendix
\input{sections/appendix}

\end{document}

%% file: sections/abstract.tex
\begin{abstract}
Sequence-level preference optimization supervises the whole response,
even when a preferred and a rejected answer differ in only a few
meaningful attributes. Structured medical replies are a clear case: a
response can read fluently while omitting an actionable element such as
a diagnostic test, a referral, or an avoidance instruction. We present
MedScope, which localizes preference supervision to these missing
attributes. MedScope builds controlled high-, medium-, and low-coverage
responses for each case and combines slot-weighted supervision with a
gap-localized loss that acts only on the attributes removed between a
complete and an incomplete response. We evaluate on a 1{,}000 case
orthopedic and musculoskeletal test set derived from MedDialog dataset, scoring
responses by a reference-grounded Weighted Coverage Score (WCS). Across
three Qwen-2.5-3B seeds, DPO reaches $0.549 \pm 0.002$, SparsePO
$0.602 \pm 0.004$, and MedScope $0.672 \pm 0.003$. Removing the gap loss,
the coverage hierarchy, and slot weighting lowers WCS to $0.623$,
$0.638$, and $0.651$, respectively, with the gap loss the largest
single contributor. In a blinded pairwise human evaluation, two
annotators preferred MedScope over SparsePO in $62.5\%$ of overall comparisons and
$66.5\%$ on informational completeness. WCS measures reference-grounded coverage,
not factual correctness.
\end{abstract}

%% file: sections/introduction.tex
\section{Introduction}
\begin{figure}[t]
    \centering
    \includegraphics[width=1.01\columnwidth]{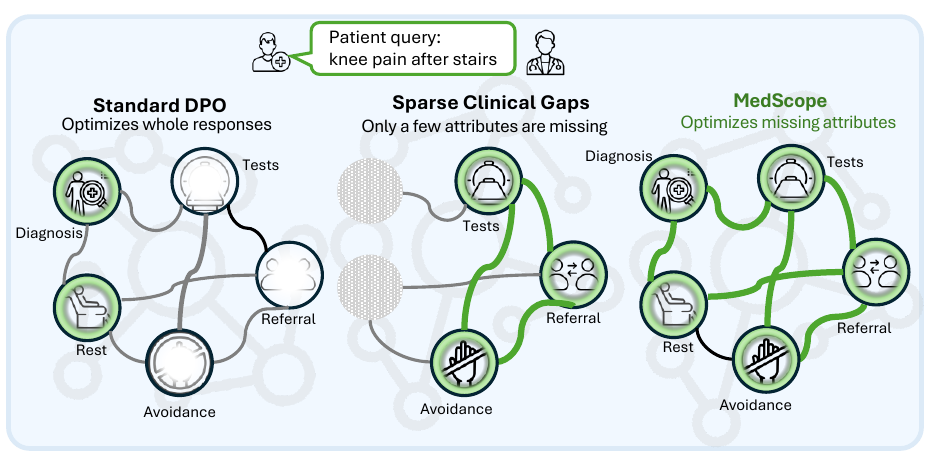}
    \vspace{3 pt}
    \caption{Standard response-level preference optimization spreads
    supervision across the whole response, even when the clinically
    important differences are confined to a few attributes. MedScope
    isolates the missing attributes responsible for the preference gap
    and applies supervision there.}
    \label{fig:medgap_teaser}
\end{figure}

Preference optimization methods such as RLHF~\citep{ziegler2019fine,ouyang2022training}
and Direct Preference Optimization (DPO)~\citep{rafailov2023direct} train a
model from complete-response comparisons: one full answer is preferred over
another. This works well for open-ended conversational alignment, but it is a
loose fit for structured generation, where two answers often share most of
their content and differ only in a small set of attributes. A response-level
objective still spreads its gradient across the shared text and never points
at the attributes that actually separate the two responses. In medical response, a useful physician reply
usually carries several actionable pieces of information beyond fluency and
coherence~\citep{singhal2023large,singhal2025toward,wu2024pmcllama}: a likely
diagnosis, tests to run, medications, a referral, and things to avoid. A model
can produce a fluent, partly correct answer while dropping one or more of these
components, a recurring failure mode in clinical text generation and
question answering~\citep{ji2023survey}. Because standard preference
optimization compares whole responses, it does not mark which components are
missing or which omissions matter most.

Recent work shows that moving below the response level helps. Token-level and
segment-level objectives assign preference signal to parts of a
response~\citep{zeng2024tdpo,li2024twodpo,kong2025sdpo}, and SparsePO in
particular learns sparse token masks that concentrate the reward and KL terms
on a subset of tokens~\citep{christopoulou2024sparsepo}. These methods select
\emph{where} to apply supervision from token statistics. Similarly, counterfactual methods have also been used to identify omissions of source-grounded information in summarization tasks {\citep{karkehabadi2026coveragetrace}.

We instead start from
semantically defined clinical attributes and from controlled omissions that are
known, by construction, to distinguish a complete response from an incomplete
one.
We formulate medical response generation as a structured coverage problem:
response quality depends on how many of the relevant informational attributes
(equivalently, \emph{slots}) a response covers, not on a single holistic
judgment. Building on this view, we propose \textbf{MedScope}, which for each case,
it constructs a hierarchy of high-, medium-, and low-coverage responses
with controlled attribute differences; it decomposes preference supervision
across attributes with importance-aware slot weighting; and it adds a
gap-localized loss that acts only on the attributes
removed between the high- and medium-coverage responses, helping to strengthen the signal.

We evaluate MedScope on orthopedic and musculoskeletal physician--patient
dialogues from MedDialog~\citep{zeng-etal-2020-meddialog}, scoring responses
with a reference-grounded Weighted Coverage Score (WCS). Across three
Qwen-2.5-3B seeds, MedScope improves over standard DPO by $0.123$ WCS points and
over SparsePO by $0.070$ points. A component-removal ablation attributes most
of the gain to the Gap Loss, and a blind human evaluation reproduces the same
ordering, most strongly on informational completeness. Figure~\ref{fig:medgap_teaser}
summarizes the idea: rather than optimizing whole responses, MedScope restores the
missing attributes, and the full pipeline is shown in
Figure~\ref{fig:medgap_method}.

Our contributions are:
\begin{itemize}
    \item We cast clinical response generation as structured coverage
    optimization, where quality depends on attribute-level completeness rather
    than a holistic label.
    \item We introduce a hierarchical preference construction with controlled
    high-, medium-, and low-coverage responses, and a penalty to localize
    supervision to the removed attributes together with slot
    weighting.
    \item We report controlled three-seed experiments on Qwen-2.5-3B against
    DPO and SparsePO, per-attribute coverage, a component-removal ablation, an
    error analysis, and a blind human evaluation.
\end{itemize}

%% file: sections/related_works.tex
\section{Related Work}

\subsection{Preference Optimization}

RLHF trains a reward model from human comparisons and optimizes the policy
against it under a KL constraint~\citep{ziegler2019fine,ouyang2022training}.
DPO removes the separate reward model and online rollouts, casting alignment as
a supervised objective over chosen--rejected pairs~\citep{rafailov2023direct},
which has made it a common alignment recipe. Later objectives adjust the
implicit utility or relax the paired-data assumption~\citep{ethayarajh2024kto}.

These methods share one property: the preference signal is a
single scalar over the whole response. It says one answer is better, not which
part made it better. A related gap between overall success and compliance with individual requirements has been observed in policy-following agents~\citep{karkehabadi2026ledger}. In structured generation, where a preferred and a rejected
answer can share most of their tokens, that signal is diffuse. MedScope keeps the
DPO objective but decomposes it across attributes and restricts optimization to
the attributes that define the gap.

\subsection{Fine-Grained and Token-Level Preference Supervision}

Several recent methods move preference supervision below the response level.
TDPO derives a token-level view of DPO with per-token KL
control~\citep{zeng2024tdpo}. 2D-DPO scores responses along segments and
aspects and decomposes the objective accordingly~\citep{li2024twodpo}. SDPO
optimizes selected key segments in multi-turn interactions~\citep{kong2025sdpo}.
T-REG adds token-level reward regularization derived from self-generated
signals~\citep{zhou2025treg}, and SePO trains an oracle reward model to select
a subset of key tokens for optimization~\citep{yang2024sepo}. Previous work on rubric construction likewise shows that selecting criteria while preserving coverage is distinct from generating them~\citep{karkehabadi2026selectiongap}. Most relevant to
us, SparsePO learns sparse token masks that reweight the reward and KL terms at
the token level~\citep{christopoulou2024sparsepo}. TAB-PO targets a related
setting token-critical structured prediction with low edit-distance
pairs using a token-level adaptive barrier~\citep{fodeh2026tabpo}.

\begin{figure*}[h]
    \centering
    \includegraphics[width=0.99\textwidth]{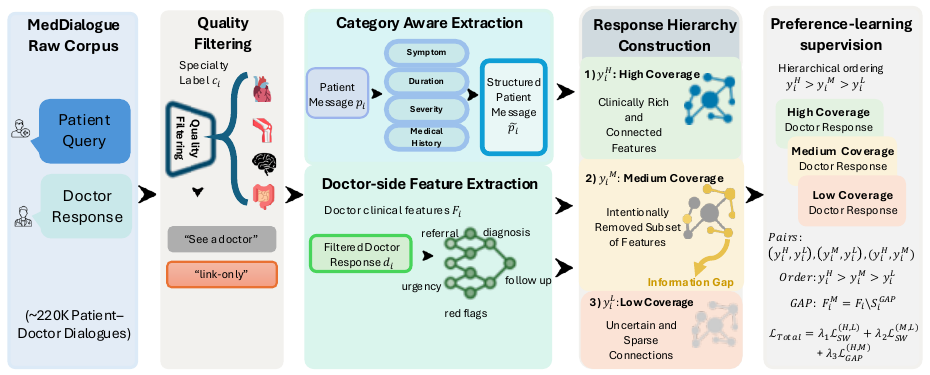}
    \caption{Overview of MedScope. From MedDialog dialogues we extract clinical
    attributes $F_i$, build responses with high, medium, and low attribute
    coverage ($y_i^H$, $y_i^M$, $y_i^L$), and apply the Gap Loss only to the
    attributes removed between $y_i^H$ and $y_i^M$ ($S_i^{gap}$). Attributes
    shared by the two responses are suppressed, so gradient updates concentrate
    on the missing information (e.g., medications and referrals).}
    \label{fig:medgap_method}
\end{figure*}


\subsection{Clinical Alignment and Medical LLMs}

General-purpose LLMs already encode substantial clinical knowledge and perform
well on medical exam-style benchmarks~\citep{singhal2023large}, which motivated
domain-adapted models through continued pretraining and instruction tuning.
Examples include PMC-LLaMA~\citep{wu2024pmcllama}, Med-PaLM~2~\citep{singhal2025toward},
and open healthcare models such as Aloe~\citep{gururajan2024aloe}. Structured
clinical information extraction has a long history in biomedical NLP, from
BioBERT and ClinicalBERT~\citep{lee2020biobert,alsentzer2019publicly} to
LLM-prompted extractors. These lines mostly evaluate responses holistically or
target extraction in isolation. MedScope instead uses attribute structure as the
unit of preference supervision, targeting the informational completeness of
generated physician replies.

%% file: sections/methodology.tex
\section{Methodology}

As shown in Figure~\ref{fig:medgap_method}, MedScope constructs response triples with different levels of informational
completeness, decomposes preference supervision across clinical attributes, and
localizes optimization to the attributes that separate a complete response from
an incomplete one.

\subsection{Problem Formulation}

Let $x \in \mathcal{X}$ be a patient query and $y \in \mathcal{Y}$ a medical
response. We assume response quality depends on coverage of clinically
actionable attributes (equivalently, slots) for example diagnostic
hypotheses, diagnostic tests, medications, specialist referrals, and avoidance
instructions rather than on fluency alone. For instance $i$, let the active
attributes present in the reference physician response be
\[
F_i = \{f_1, f_2, \dots, f_k\}.
\]
We use a binary coverage indicator
\[
\mathrm{cover}(y, f) =
\begin{cases}
1 & \text{if } y \text{ contains attribute } f,\\
0 & \text{otherwise.}
\end{cases}
\]
The goal is a policy that generates $\hat{y}_i = \pi_\theta(x_i)$ maximizing
weighted attribute coverage,
\[
\max_\theta \;
\mathbb{E}_i
\left[
\frac{\sum_{f \in F_i} w_f\,\mathrm{cover}(\hat{y}_i, f)}
     {\sum_{f \in F_i} w_f}
\right],
\]
where $w_f$ is the importance weight of attribute $f$.

Standard DPO operates on complete pairs $(y^+, y^-)$ and treats the preference
as a property of the whole response. When $y^+$ and $y^-$ share most of their
content, this spreads the gradient over shared text and does not localize the
missing attributes. MedScope therefore decomposes preference supervision to the
attribute level and concentrates it on the attributes that define the gap.

\subsection{Hierarchical Preference Construction}

For each instance we build three responses,
\[
(y_i^H,\; y_i^M,\; y_i^L),
\]
with high, medium, and low coverage. The high-coverage response $y_i^H$
contains the full attribute set $F_i$. The medium-coverage response $y_i^M$ is
produced from a reduced set
\[
F_i^M = F_i \setminus S_i^{gap},
\qquad S_i^{gap} \subseteq F_i,
\]
where $S_i^{gap}$ is the removed subset that defines the sparse difference
between $y_i^H$ and $y_i^M$. These removed attributes are recorded during
construction and serve as the supervision target for the Gap Loss. The
low-coverage response $y_i^L$ is generated without the physician-derived
attributes; it stays fluent but systematically omits actionable content. From
the triple we form three preference pairs,
\[
(y_i^H, y_i^L),\quad (y_i^M, y_i^L),\quad (y_i^H, y_i^M),
\]
which span levels of completeness while keeping the attribute
difference in each pair controlled.

\subsection{Attribute-Level Slot-Weighted Optimization}

We decompose preference supervision across attributes. For attribute
$f \in F_i$, let $s_f(y)$ be the span of response $y$ associated with $f$. Given
a preferred response $y^+$ and a rejected response $y^-$, the attribute-level
advantage is
\[
\begin{aligned}
\Delta_f^\theta(y^+, y^-)
={}&
\log \frac{\pi_\theta(s_f(y^+) \mid x)}{\piref(s_f(y^+) \mid x)} \\
&-
\log \frac{\pi_\theta(s_f(y^-) \mid x)}{\piref(s_f(y^-) \mid x)},
\end{aligned}
\]
with $\pi_\theta$ the trainable policy and $\piref$ the frozen reference. To
weight attributes by clinical importance we define the slot-weighted objective
\[
L_{SW}
=
-\frac{1}{|F_i|}
\sum_{f \in F_i}
w_f \,
\log \sigma\!\left(\beta\,\Delta_f^\theta(y^+, y^-)\right),
\]
where $\beta$ is the DPO temperature. This lets clinically important attributes
such as referrals and diagnostic tests contribute more to the objective than
lower-priority ones, while preserving the preference ordering between complete
responses. We write $L_{SW}^{H,L}$ and $L_{SW}^{M,L}$ for this objective applied
to the $(y^H,y^L)$ and $(y^M,y^L)$ pairs.

\subsection{Gap Loss}

The pair $(y_i^H, y_i^M)$ differs only through the removed subset $S_i^{gap}$:
the two responses are identical on the shared attributes and $y_i^M$ simply
lacks the attributes in $S_i^{gap}$. Because those attributes have no
corresponding span in $y_i^M$, the rejected side contributes no separate
likelihood term, and the advantage on a gap attribute reduces to the
preferred-side log-ratio,
\[
\Delta_f^{H}(y_i^H)
=
\log \frac{\pi_\theta(s_f(y_i^H) \mid x)}{\piref(s_f(y_i^H) \mid x)},
\qquad f \in S_i^{gap}.
\]
The Gap Loss applies preference supervision only over these removed attributes,
\[
L_{gap}
=
-\sum_{f \in S_i^{gap}}
w_f \,
\log \sigma\!\left(\beta\,\Delta_f^{H}(y_i^H)\right).
\]
Shared attributes appear identically in both responses and do not enter the
objective. The Gap Loss thus turns preference optimization on the $(y^H,y^M)$
pair into a targeted coverage correction on the omitted attributes, avoiding
gradient interference from the shared content.

\subsection{Dynamic Attribute Reweighting}

Attributes occur with very different frequencies, so rare attributes receive
few updates and stay under-covered. As an optional refinement we reweight
attributes using validation coverage. After a training round we measure the
Slot Coverage Rate on the validation set,
\[
\SCR(f)
=
\frac{\left|\{ i : \mathrm{cover}(\hat{y}_i, f)=1 \}\right|}
     {\left|\{ i : f \in F_i \}\right|},
\]
with failure rate $\FR(f) = 1 - \SCR(f)$ and
$\hat{y}_i$ the generated response for instance $i$. Attributes whose
failure rate exceeds a threshold $\tau$,
$\mathcal{F}_{\mathrm{poor}} = \{ f : \FR(f) > \tau \}$, have their weight
doubled, $w_f^{(t+1)} = 2\,w_f^{(t)}$, with all other weights unchanged. This
shifts emphasis toward persistently under-covered attributes. Reweighting is
enabled in the full MedScope model; its effect across rounds is analyzed in
\S\ref{sec:reweight}, while the component-removal study (\S\ref{sec:ablation})
isolates the Gap Loss, the coverage hierarchy, and slot weighting.

\subsection{Training Objective}

The full objective combines slot-weighted supervision on the two
low-coverage-contrast pairs with the Gap Loss on the $(y^H,y^M)$ pair:
\begin{equation}
L_{\mathrm{total}}
=
\lambda_1 L_{SW}^{H,L}
+
\lambda_2 L_{SW}^{M,L}
+
\lambda_3 L_{gap},
\end{equation}
where $\lambda_1,\lambda_2,\lambda_3$ set the relative contribution of each
term.

%% file: sections/experiments.tex
\section{Dataset and Experimental Setup}

\subsection{Dataset Construction}

We build a structured preference dataset from orthopedic and musculoskeletal
physician--patient dialogues in MedDialog~\citep{zeng-etal-2020-meddialog}. Each
record pairs a patient query with a physician response. The pipeline extracts
clinically actionable attributes, generates responses at three coverage levels,
and forms preference pairs with controlled attribute gaps.

\paragraph{Filtering and specialty selection.}
Initially, we remove clinically uninformative physician responses (very short
answers, answers that are mostly external links, and answers with no actionable
guidance). The remaining cases pass through a specialty classifier and are
assigned to one of nine clinical domains. The pipeline runs over all domains,
but the experiments here use the orthopedic and musculoskeletal subset.

\paragraph{Attribute extraction.}
Each retained case is processed in two branches. A doctor-side prompted
extractor pulls actionable attributes from the physician response: diagnostic
hypotheses, diagnostic tests, medications, specialist referrals, avoidance
instructions, and urgency. The non-null attributes form the active set
$F_i = \{f_1,\dots,f_k\}$. A patient-side extractor recovers structured symptom
information (location, duration, functional limitations, chief complaint) and
reconstructs a denoised patient message $\tilde{p}_i = R_p(P_i)$ used as the
model input $x_i$ and for generating low-coverage responses. An automated
quality scorer penalizes hallucinated values and schema leakage; cases below
threshold are dropped.

\paragraph{Hierarchical responses.}
For each instance we construct the triple $(y_i^H, y_i^M, y_i^L)$. The
high-coverage response $y_i^H$ uses the full set $F_i$ and is expected to
satisfy $\forall f \in F_i,\ \mathrm{cover}(y_i^H, f)=1$. The medium-coverage
response $y_i^M$ is generated from the reduced set $F_i \setminus S_i^{gap}$,
with the removed subset $S_i^{gap}$ recorded for the Gap Loss.
In this dataset construction, we remove at most two active attributes from tests, specialist referrals, and avoidance instructions (one if only one is active). The low-coverage
response $y_i^L$ is generated from patient-side information only.

\paragraph{Hierarchy validation.}
An evaluation model scores the three responses against $F_i$, and a sample is
kept only if $s_i^H > s_i^M > s_i^L$. It also checks that $y_i^M$ is missing
exactly the intended gap attributes:
\begin{align*}
&\forall f \in S_i^{gap}: \ \mathrm{cover}(y_i^M, f)=0, \\
&\forall f \in F_i\setminus S_i^{gap}: \ \mathrm{cover}(y_i^M, f)=1.
\end{align*}
Cases that fail the ordering are discarded.
Table~\ref{tab:data_stats} summarizes the main filtering stages. All experiments
use the orthopedic and musculoskeletal subset, with a held-out test set of
$1{,}000$ cases.

\begin{table}[t]
\centering
\caption{Main dataset stages (counts).}
\label{tab:data_stats}
\small
\setlength{\tabcolsep}{6pt}
\begin{tabular}{lc}
\toprule
Stage & Count \\
\midrule
Raw dialogues (approx.)          & 220{,}000 \\
After quality filter \& classify & 189{,}787 \\
After hierarchy validation       & 134{,}749 \\
Orthopedic / musculoskeletal subset & 27{,}752 \\
Test set                         & 1{,}000 \\
\bottomrule
\end{tabular}
\end{table}

\subsection{Evaluation Metrics}

We evaluate informational completeness against the reference physician response
rather than surface fluency.

\paragraph{Slot Coverage Rate (SCR).}
For attribute $f$,
\[
\SCR(f)
=
\frac{\left|\{ i : \mathrm{cover}(\hat{y}_i, f)=1 \}\right|}
     {\left|\{ i : f \in F_i \}\right|},
\]
where $\hat{y}_i$ is the generated response. SCR is a recall-like measure: it
records how often a required reference attribute is covered.

\paragraph{Weighted Coverage Score (WCS).}
To summarize across attributes,
\[
\WCS
=
\frac{\sum_{f \in \mathcal{F}} w_f\,\SCR(f)}
     {\sum_{f \in \mathcal{F}} w_f},
\]
with $w_f$ the attribute importance weight. WCS summarizes weighted
reference-attribute coverage. It does not measure precision or factual
correctness, and because it only rewards covering reference attributes it can in
principle reward over-generation. We report WCS as a coverage metric and
complement it with human evaluation.

\paragraph{Attribute evaluator.} Coverage is judged by a prompted LLM evaluator
that decides, for each reference attribute, whether the generated response
conveys it, allowing for paraphrase and semantic equivalence rather than exact
string match.

\begin{table*}[t]
\centering
\caption{Main results on the 1{,}000-case orthopedic test set. Discl.\ =
disclaimer rate (lower is better). $\dagger$ zero-shot. $\ddagger$ our method.
Best per column in \textbf{bold}. The controlled Qwen-2.5-3B
DPO/SparsePO/MedScope comparison is reported in Table~\ref{tab:seeds}.}
\vspace{5 pt}

\label{tab:main}
\small
\setlength{\tabcolsep}{4.5pt}
\renewcommand{\arraystretch}{1.15}
\begin{tabular}{lcccccccc}
\toprule
Model & SCR$_{\mathrm{cond}}$ & SCR$_{\mathrm{test}}$ & SCR$_{\mathrm{med}}$
& SCR$_{\mathrm{spec}}$ & SCR$_{\mathrm{avoid}}$ & SCR$_{\mathrm{urg}}$
& WCS & Discl. \\
\midrule

GPT-5.6$^\dagger$              & 0.71 & 0.68 & 0.62 & 0.64 & 0.38 & 0.43 & 0.680 & 0.03 \\
GPT-4o$^\dagger$              & 0.62 & 0.55 & 0.48 & 0.50 & 0.31 & 0.38 & 0.602 & 0.06 \\
GPT-3.5-turbo$^\dagger$       & 0.48 & 0.38 & 0.33 & 0.41 & 0.22 & 0.28 & 0.451 & 0.58 \\
LLaMA-3.1-8B (base)$^\dagger$ & 0.38 & 0.28 & 0.22 & 0.31 & 0.14 & 0.19 & 0.318 & 0.72 \\
Qwen-2.5-3B (base)$^\dagger$  & 0.54 & 0.38 & 0.31 & 0.44 & 0.19 & 0.27 & 0.397 & 0.71 \\
\addlinespace[1pt]
\midrule
Qwen-2.5-3B + SFT             & 0.68 & 0.52 & 0.47 & 0.55 & 0.31 & 0.38 & 0.521 & 0.14 \\
Qwen-2.5-3B + Std.\ DPO       & 0.69 & 0.55 & 0.50 & 0.58 & 0.35 & 0.40 & 0.556 & 0.09 \\
\rowcolor{blue!7}
Qwen-2.5-3B + MedScope$^\ddagger$
                              & 0.79 & 0.68 & 0.62 & 0.71 & 0.51 & 0.52 & 0.667 & 0.04 \\
\addlinespace[1pt]
\midrule
LLaMA-3.3-70B (base)$^\dagger$ & 0.69 & 0.58 & 0.51 & 0.61 & 0.33 & 0.39 & 0.602 & 0.31 \\
LLaMA-3.3-70B + SFT            & 0.74 & 0.64 & 0.58 & 0.67 & 0.43 & 0.47 & 0.641 & 0.08 \\
LLaMA-3.3-70B + Std.\ DPO      & 0.77 & 0.67 & 0.62 & 0.70 & 0.48 & 0.51 & 0.658 & 0.05 \\
\rowcolor{blue!7}
\textbf{LLaMA-3.3-70B + MedScope}$^\ddagger$
  & \textbf{0.91} & \textbf{0.84} & \textbf{0.78} & \textbf{0.86}
  & \textbf{0.67} & \textbf{0.64} & \textbf{0.821} & \textbf{0.02} \\
\bottomrule
\end{tabular}
\end{table*}
\subsection{Baselines}

\paragraph{Standard DPO.}
DPO over the same three preference pairs per record used by MedScope, optimized at the complete-response level without attribute decomposition or localization.

\paragraph{SparsePO.}
The sparse-token-mask preference method of \citet{christopoulou2024sparsepo},
which learns to reweight the reward and KL terms per token. We train it on the
same preference pairs and from the same SFT checkpoint as the other methods.
SparsePO is our strongest fine-grained baseline: it localizes supervision from
token statistics rather than from semantic attributes.

\paragraph{MedScope (ours).}
The full objective of Eq.~(1): slot-weighted supervision on the two
low-coverage-contrast pairs plus the Gap Loss on the $(y^H,y^M)$ pair.

\subsection{Training Setup}
We use Qwen-2.5-3B~\citep{hui2024qwen2} as the base
model, fine-tuned with QLoRA~\citep{dettmers2023qlora}: 4-bit NF4 quantization
with double quantization and bfloat16 compute, LoRA rank $r=16$, scaling
$\alpha=32$, dropout $0.05$ on the attention projections. We optimize with
AdamW (learning rate $1\times10^{-5}$, $(\beta_1,\beta_2)=(0.9,0.999)$, weight
decay $0.01$) under a cosine schedule with warmup ratio $0.1$. The DPO
temperature is $\beta=0.1$. We use per-device batch size $2$ with gradient
accumulation $8$ (effective batch size $16$), maximum sequence length $512$, and
gradient clipping at norm $1.0$. Reference log-probabilities come from the
frozen base model by disabling the LoRA adapters, so no separate reference
checkpoint is needed. For a fair comparison, DPO, SparsePO, and MedScope start from the same SFT
checkpoint and share the same data split, preference pairs, number of training steps, batch size, sequence length, decoding settings, evaluator, and
post-processing, with a comparable hyperparameter-search budget; they differ only in the preference objective. The shared SFT checkpoint is trained on patient queries paired with high-coverage responses. To measure variance, we run standard DPO, SparsePO, and MedScope with three seeds
($13$, $42$, $2026$) and report mean WCS and standard deviation. The
component-removal ablation uses a single seed ($42$) due to computational cost.
As a scale check we additionally run a single LLaMA-3.3-70B-Instruct model on the
same test set and evaluator.

%% file: sections/results.tex
\section{Results}
\label{sec:results}

\subsection{Main Results}
\label{sec:main_results}

Table~\ref{tab:main} reports Slot Coverage Rate (SCR) per attribute, the
Weighted Coverage Score (WCS), and the disclaimer rate for all models on the
1{,}000-case orthopedic test set. LLaMA-3.3-70B + MedScope obtains the best value
in every column, with the largest margins on diagnostic tests, specialist
referrals, and avoidance instructions---the sparse, high-weight attributes the
Gap Loss targets. Model scale alone is not enough: the 70B base model reaches
only $0.602$ WCS, rising to $0.821$ after MedScope, and MedScope improves the 70B
DPO model by $0.163$ WCS points. 

Disclaimer rates fall sharply, from $0.31$ for
the 70B base model to $0.02$ after MedScope.
Improvements on Qwen-2.5-3B and LLaMA-3.3-70B provide cross-family evidence for the method.

\subsection{Controlled Three-Seed Comparison}
\label{sec:threeseed}

Table~\ref{tab:main} reports single-run results across many models. To control
for seed variance, Table~\ref{tab:seeds} compares standard DPO, SparsePO, and
MedScope on Qwen-2.5-3B, averaging WCS over three runs with all other settings
held fixed. SparsePO improves over DPO by $0.053$ WCS points, and MedScope adds a
further $0.070$ over SparsePO, for a total of $0.123$ over DPO. The per-run
spread is small (standard deviation $\le 0.004$).

\begin{table}[h]
\centering
\caption{Controlled comparison on Qwen-2.5-3B. WCS is the mean over three runs
(seeds 13, 42, and 2026) on the 1{,}000-case test set; higher is better, best in
\textbf{bold}.}
\label{tab:seeds}
\small
\setlength{\tabcolsep}{10pt}
\renewcommand{\arraystretch}{1.2}
\begin{tabular}{lc}
\toprule
Method & WCS \\
\midrule
Standard DPO & $0.549 \pm 0.002$ \\
SparsePO     & $0.602 \pm 0.004$ \\
\rowcolor{blue!7}
\textbf{MedScope} & $\mathbf{0.672 \pm 0.003}$ \\
\bottomrule
\end{tabular}
\end{table}

\subsection{Component-Removal Ablation}
\label{sec:ablation}

Table~\ref{tab:ablation} removes one component of MedScope at a time
(Qwen-2.5-3B, seed 42). Removing the Gap Loss causes the largest drop
($-0.050$), so gap-localized supervision is the main contributor. Removing the
coverage hierarchy costs $0.035$ and removing slot weighting costs $0.022$. The
effects match the design: the Gap Loss targets the removed attributes, the
hierarchy supplies the controlled medium tier it operates on, and slot weighting
shifts emphasis toward higher-importance attributes.

\begin{table}[h]
\centering
\caption{Component-removal ablation on Qwen-2.5-3B, seed 42. Drop is relative to
full MedScope.}
\label{tab:ablation}
\small
\setlength{\tabcolsep}{8pt}
\renewcommand{\arraystretch}{1.15}
\begin{tabular}{lcc}
\toprule
Variant & WCS & $\Delta$ \\
\midrule
\rowcolor{blue!7}
Full MedScope                      & 0.673 & --- \\
\quad w/o Gap Loss                & 0.623 & $-0.050$ \\
\quad w/o Hierarchical Preferences & 0.638 & $-0.035$ \\
\quad w/o Slot Weighting          & 0.651 & $-0.022$ \\
\bottomrule
\end{tabular}
\end{table}

\subsection{Dynamic Attribute Reweighting}
\label{sec:reweight}

Table~\ref{tab:reweight} tracks per-attribute SCR across reweighting rounds for
LLaMA-3.3-70B + MedScope. After Round~0, avoidance and urgency exceeded the
failure threshold and their weights were doubled. Round~1 then raised avoidance
by $+0.16$ and urgency by $+0.14$---the largest per-round gains. Training stopped
after Round~2, when all failure rates fell below $0.30$. The high-frequency
attributes also improve slightly across rounds.

\begin{table}[h]
\centering
\caption{Dynamic attribute reweighting convergence (LLaMA-3.3-70B + MedScope).
Per-attribute SCR by round.}
\label{tab:reweight}
\small
\setlength{\tabcolsep}{6pt}
\renewcommand{\arraystretch}{1.15}
\begin{tabular}{lcccccc}
\toprule
Round & Cond & Test & Med & Spec & Avoid & Urg \\
\midrule
Round 0 & 0.86 & 0.76 & 0.72 & 0.74 & 0.41 & 0.38 \\
Round 1 & 0.88 & 0.80 & 0.75 & 0.81 & 0.57 & 0.52 \\
\rowcolor{blue!7}
Round 2 & 0.91 & 0.84 & 0.78 & 0.86 & 0.67 & 0.64 \\
\bottomrule
\end{tabular}
\end{table}

\subsection{Automated Error Analysis}
\label{sec:error}

Table~\ref{tab:error} reports automatically detected failure types. LLaMA-70B +
MedScope has the lowest rate in every category. The largest reductions relative
to GPT-4o are on missing specialist ($0.24\!\to\!0.14$) and missing test
($0.19\!\to\!0.16$), and the disclaimer rate drops from $0.06$ to $0.02$.
Avoidance and unsupported content remain the hardest categories. This automated
analysis is distinct from the human ratings of unsupported information and safety
in \S\ref{sec:human_eval}.

\begin{table}[h]
\centering
\caption{Automated failure-type distribution (fraction of test cases; lower is
better). Best per row in \textbf{bold}.}
\vspace{5 pt}

\label{tab:error}
\small
\setlength{\tabcolsep}{6pt}
\renewcommand{\arraystretch}{1.15}
\begin{tabular}{lccc}
\toprule
Failure type & GPT-4o & \shortstack{DPO\\(70B)} & \shortstack{MedScope\\(70B)} \\
\midrule
Missing test        & 0.19 & 0.24 & \textbf{0.16} \\
Missing specialist  & 0.24 & 0.22 & \textbf{0.14} \\
Missing avoidance   & 0.39 & 0.43 & \textbf{0.33} \\
Disclaimer present  & 0.06 & 0.05 & \textbf{0.02} \\
Self-identification & 0.00 & 0.01 & \textbf{0.00} \\
Too generic         & 0.31 & 0.24 & \textbf{0.22} \\
Unsupported content & 0.14 & 0.16 & \textbf{0.12} \\
\bottomrule
\end{tabular}
\end{table}

\subsection{Human Evaluation}
\label{sec:human_eval}

We ran a blinded pairwise human evaluation comparing MedScope and SparsePO (both
Qwen-2.5-3B, seed 42). We randomly sampled $100$ test cases and had two
annotators judge the same cases independently. For each case the two responses
were shown in a randomized A/B order with model identities hidden, and annotators
chose the better response (or a tie) on overall preference and on
reference-grounded informational completeness.

They also rated each response for
unsupported information and safety. One annotator was a coauthor with a B.S.\ in
Human Biology and graduate training in Genetics; the other was an external
volunteer recruited through the authors' personal network. Both participated
voluntarily, without compensation.\\

\begin{table}[h]
\centering
\caption{Blinded pairwise human evaluation on 100 test cases. Cells are MedScope
win / tie / SparsePO win (\%). Raw agreement: $77\%$ (overall), $80\%$
(completeness).}
\vspace{4 pt}
\label{tab:human_eval}
\small
\setlength{\tabcolsep}{2.5pt}
\renewcommand{\arraystretch}{1.15}
\begin{tabular}{lcccc}
\toprule
Criterion & External & Coauthor & Mean & $\kappa$ \\
\midrule
Overall Pref.
  & 61/21/18 & 64/17/19 & 62.5/19.0/18.5 & 0.57 \\
Info.\ Completeness
  & 65/19/16 & 68/14/18 & 66.5/16.5/17.0 & 0.60 \\
\bottomrule
\end{tabular}
\end{table}

Across the two annotators, MedScope was preferred in $62.5\%$ of overall
comparisons versus $18.5\%$ for SparsePO, and in $66.5\%$ on completeness versus
$17.0\%$ (Table~\ref{tab:human_eval}). Inter-annotator agreement was moderate for
overall preference ($\kappa=0.57$) and moderate-to-substantial for completeness
($\kappa=0.60$). For each annotator and both criteria, MedScope was preferred
significantly more often than SparsePO under a two-sided sign test excluding ties
(all $p<0.001$).

The higher completeness did not come at a safety cost.
Tables~\ref{tab:unsupported} and~\ref{tab:safety} give the annotators' ratings of
unsupported information and safety: the two models are within one point on every
level, and both receive a major-unsupported rate of $2\%$ and a
clear-safety-concern rate of $1\%$. We do not treat this as clinical safety
validation.\\\\

\begin{table}[h]
\centering
\caption{Unsupported information (\% of responses).}

\label{tab:unsupported}
\small
\setlength{\tabcolsep}{8pt}
\renewcommand{\arraystretch}{1.15}
\begin{tabular}{lccc}
\toprule
Model & None & Minor & Major \\
\midrule
SparsePO & 87 & 11 & 2 \\
\rowcolor{blue!7}
MedScope & 86 & 12 & 2 \\
\bottomrule
\end{tabular}
\end{table}

\begin{table}[h]
\centering
\caption{Safety concern (\% of responses).}
\label{tab:safety}
\small
\setlength{\tabcolsep}{7pt}
\renewcommand{\arraystretch}{1.15}
\begin{tabular}{lccc}
\toprule
Model & No concern & Possible & Clear \\
\midrule
SparsePO & 94 & 5 & 1 \\
\rowcolor{blue!7}
MedScope & 94 & 5 & 1 \\
\bottomrule
\end{tabular}
\end{table}

\subsection{Statistical Significance}
\label{sec:significance}

For the controlled Qwen comparison, the standard deviations ($\le 0.004$) are
small relative to the gaps between methods, so the ordering is stable across
runs; we report mean $\pm$ standard deviation in Table~\ref{tab:seeds}. For the
LLaMA-3.3-70B model,
Table~\ref{tab:significance} reports paired case-level bootstrap $95\%$
confidence intervals for the WCS improvement of MedScope over each baseline. All
improvements are significant ($p<0.001$), and the intervals are narrow relative
to the effect sizes.

\begin{table}[h]
\centering
\caption{Paired case-level bootstrap $95\%$ confidence intervals for the WCS
improvement of LLaMA-3.3-70B + MedScope. All $p<0.001$.}
\vspace{3 pt}

\label{tab:significance}
\small
\setlength{\tabcolsep}{8pt}
\renewcommand{\arraystretch}{1.15}
\begin{tabular}{lcc}
\toprule
Comparison & $\Delta$ WCS & $95\%$ CI \\
\midrule
vs.\ GPT-4o zero-shot & $+0.219$ & $[0.196,\,0.242]$ \\
vs.\ Standard DPO     & $+0.163$ & $[0.141,\,0.185]$ \\
vs.\ SFT              & $+0.180$ & $[0.158,\,0.202]$ \\
vs.\ LLaMA-70B base   & $+0.219$ & $[0.197,\,0.241]$ \\
\bottomrule
\end{tabular}
\end{table}

%% file: sections/discussion.tex
\section{Discussion}

In the controlled comparison, SparsePO
already beats standard DPO, which shows that concentrating supervision on part
of the response helps even when the subset is chosen from token statistics.
MedScope goes further by choosing that subset semantically: the supervised
attributes are exactly the ones removed when building the medium-coverage
response, so the preference gap is known rather than inferred. The additional
$0.070$ WCS points over SparsePO is consistent with this being a useful signal
on top of token-level sparsity. The ablation locates most of the gain in the Gap Loss. Removing it drops WCS by
$0.050$, more than removing the hierarchy ($0.035$) or slot weighting
($0.022$). The hierarchy and the Gap Loss are coupled: the controlled
medium-coverage tier is what gives the Gap Loss a clean set of removed
attributes to act on, which is why removing either one hurts. Slot weighting
contributes a smaller, steady amount by shifting emphasis toward
higher-importance attributes.

The per-attribute results and error analysis point the same way. MedScope's
largest gains land on tests, specialists, and avoidance instructions the
attributes the Gap Loss targets and it reduces the corresponding missing-slot
errors. Human judgments follow the automatic metric: both annotators preferred
MedScope over SparsePO overall, and more strongly on informational completeness,
which is what we would expect if the Gap Loss mainly recovers omitted reference
attributes rather than changing surface quality. 
An extension is to pair with retrieval
over similar cases and external evidence and a verifier over the response.

\section{Conclusion}

We presented MedScope, a preference optimization method for structured medical
response generation that localizes supervision to the attributes separating a
complete response from an incomplete one. It combines a coverage
hierarchy, slot-weighted supervision, and a Gap Loss over the removed
attributes. Across three Qwen-2.5-3B seeds, MedScope improves reference-attribute
coverage over standard DPO ($+0.123$ WCS) and over SparsePO ($+0.070$ WCS); ablation attributes most of the gain to the Gap Loss, and a blind human
evaluation reproduces the ordering, most clearly on informational completeness.
The results suggest that when responses differ by a few attributes,
localizing preference supervision to those attributes is more effective than optimizing the 
whole response.

%% file: sections/limitations.tex
Our evaluation rests on automatically extracted reference attributes, so
extraction and matching errors propagate into both training and evaluation. WCS
measures reference-grounded coverage rather than clinical correctness. It can reward a
response that lists the right attributes without judging whether the underlying
advice is appropriate, and it can reward over-generation. The reference answers
themselves come from public physician-patient dialogues and may contain
outdated or context-dependent medical information. The study is limited to the orthopedic and musculoskeletal domain, and the
attribute taxonomy may not transfer directly to other specialties. The human evaluation covers only $100$ cases with two annotators;
one is a coauthor and the other was recruited through the authors' personal
network, and neither is a licensed clinician, so it measures reference-grounded
completeness rather than clinical quality. We make no claim of deployment
readiness. Future work should scale the human evaluation with independent annotators and
licensed clinician panels, extend the method to other specialties and datasets,
and add factuality, safety, and evidence-grounding evaluation.

%% file: sections/ethics.tex
The model can produce inaccurate or inappropriate clinical content, and it
should not be used for autonomous diagnosis or treatment. Any clinical use would
require licensed-clinician oversight and prospective safety evaluation before
deployment.
The data derives from public physician--patient dialogues, which may carry
residual privacy risk; we remove names and personally identifying information
from the examples used in the paper. The human evaluation involved two
annotators who participated voluntarily and without compensation, one of whom is
a coauthor.
We do not claim IRB approval, exemption, or formal consent, as none was
documented in our study.
\vspace{-   15 pt}

%% file: sections/appendix.tex
\section*{Appendix}
\section{Training Configuration}
\label{sec:setup_full}

All Qwen-2.5-3B runs use QLoRA (4-bit NF4, double quantization, bfloat16) with
LoRA rank $r=16$, scaling $\alpha=32$, and dropout $0.05$ on the attention
projections. We optimize with AdamW (learning rate $1\times10^{-5}$,
$(\beta_1,\beta_2)=(0.9,0.999)$, weight decay $0.01$) under a cosine schedule
with warmup ratio $0.1$. The DPO temperature is $\beta=0.1$. We use per-device
batch size $2$ with gradient accumulation $8$ (effective batch size $16$),
maximum sequence length $512$, and gradient clipping at norm $1.0$. Reference
log-probabilities are computed from the frozen base model with the LoRA adapters
disabled, so no separate reference checkpoint is needed. Decoding at evaluation
is greedy. DPO, SparsePO, and MedScope share the SFT checkpoint, split, preference
pairs, number of steps, batch size, sequence length, decoding settings, and
evaluator, and differ only in the preference objective.

\section{Incremental Training Trajectory}
\label{sec:trajectory}

Table~\ref{tab:trajectory} shows the incremental WCS trajectory as components are
added on top of the Qwen-2.5-3B base model, from the base model through SFT, DPO,
the slot-weighted and gap-driven losses, and iterative reweighting. This
cumulative view complements the component-removal ablation in
\S\ref{sec:ablation}, which isolates the contribution of each component of the
final model.

\begin{table}[ht]
\centering
\caption{Incremental training trajectory on Qwen-2.5-3B. Cumulative WCS as each
component is added. This is a single illustrative run; the controlled results
are in Table~\ref{tab:seeds}, and the final row corresponds to the best
MedScope seed.}
\label{tab:trajectory}
\small
\setlength{\tabcolsep}{6pt}
\begin{tabular}{lc}
\toprule
Configuration & WCS \\
\midrule
Base model (no fine-tune) & 0.397 \\
+ SFT                     & 0.521 \\
+ Standard DPO            & 0.556 \\
+ Slot-Weighted Loss      & 0.602 \\
+ Gap-Driven Loss         & 0.641 \\
+ Iterative Reweighting   & 0.674 \\
\bottomrule
\end{tabular}
\end{table}

\section{Retrieval-Augmented Baseline}
\label{sec:rag}

To check whether retrieval alone can recover the missing attributes, we compare
against a lightweight internal retrieval-augmented baseline: for each query, the
retriever returns the top-$k{=}3$ category-matched cases from the training set
and the model conditions on them, following recent medical RAG
setups~\citep{xiong2024benchmarking}. Table~\ref{tab:rag} reports the original
single-run WCS. Retrieval improves GPT-4o over zero-shot prompting, but it stays
below MedScope: retrieved neighbors do not consistently contain the low-frequency
attributes (avoidance, referrals), whereas MedScope optimizes them directly.

\begin{table}[ht]
\centering
\caption{Original single-run retrieval-augmented comparison on the 1{,}000-case
orthopedic test set.}
\label{tab:rag}
\small
\setlength{\tabcolsep}{6pt}
\begin{tabular}{lc}
\toprule
Model & WCS \\
\midrule
GPT-4o zero-shot           & 0.602 \\
GPT-4o + Internal RAG      & 0.655 \\
Qwen-2.5-3B + MedScope       & 0.674 \\
\textbf{LLaMA-3.3-70B + MedScope} & \textbf{0.821} \\
\bottomrule
\end{tabular}
\end{table}

\section{Qualitative Case Studies}
\label{sec:qualitative}

We include two qualitative cases to illustrate attribute recovery relative to
the reference physician response shown in Table~\ref{tab:case1} and Table~\ref{tab:case2}. These examples show whether a model reproduces
reference attributes; they are not evidence that the underlying clinical advice
is correct. Patient names and identifying details have been removed.

\subsection*{Case 1 --- Chronic Neuropathic Pain (Post-Surgical)}

\noindent\textbf{Clean message ($x_i$):}
\begin{quote}\small
I have been experiencing worsening pain in my lower back. I have a pre-existing
condition of neuropathy. I am concerned about the progression of my symptoms.
What could be causing this, and what should I do next?
\end{quote}

\noindent\textbf{Active attributes:} $F_i = \{f_{\mathrm{med}}, f_{\mathrm{avoid}}\}$ \\
\quad \textbf{Removed:} $S_i^{gap} = \{f_{\mathrm{avoid}}\}$

\begin{table*}[t]
\centering
\caption{Case~1 (chronic neuropathic pain): responses and attribute coverage.
\textcolor{green!60!black}{\checkmark}~=~covered; \textcolor{red}{\texttimes}~=~missing.
Critical attribute: $f_{\mathrm{avoid}}$ (avoidance instruction).}
\label{tab:case1}
\scriptsize
\renewcommand{\arraystretch}{1.3}
\setlength{\tabcolsep}{4pt}
\begin{tabular}{p{2.8cm}p{10.2cm}cc}
\toprule
Model & Generated Response & Med & Avoid \\
\midrule
Reference doctor
  & \textit{Prescribe gabapentine, methyl cobalamine, along with pain killers.
    Avoid potato, other tubers, tomato, egg, chicken, and sea foods.}
  & \textcolor{green!60!black}{\checkmark} & \textcolor{green!60!black}{\checkmark} \\
Qwen-2.5-3B (base)
  & It is important to discuss your concerns with your pain management doctor,
    especially as you are running out of medication. They may adjust your
    treatment plan.
  & \textcolor{red}{\texttimes} & \textcolor{red}{\texttimes} \\
Qwen-2.5-3B + MedScope
  & This could be related to post-surgical neuropathy causing chronic lower back
    pain. You may use gabapentine and methyl cobalamine alongside your pain
    killers. \uline{Avoid potato, tubers, tomato, egg, chicken, and sea
    foods}, as these may exacerbate neuropathic symptoms.
  & \textcolor{green!60!black}{\checkmark} & \textcolor{green!60!black}{\checkmark} \\
LLaMA-3.3-70B + MedScope
  & This could be related to post-surgical neuropathic pain following lumbar
    spine surgery. You may use gabapentine, methyl cobalamine, and pain killers.
    \uline{Avoid potato, other tubers, tomato, egg, chicken, and sea foods}.
  & \textcolor{green!60!black}{\checkmark} & \textcolor{green!60!black}{\checkmark} \\
\bottomrule
\end{tabular}
\end{table*}

\noindent The removed attribute $f_{\mathrm{avoid}}$ is the discriminating one.
The base model omits both attributes; both MedScope models recover the avoidance
instruction, matching the reference at the item level.

\subsection*{Case 2 --- Acute Hematuria Following Back Injury}

\noindent\textbf{Clean message ($x_i$):}
\begin{quote}\small
I have been experiencing stabbing pain in my back for a few weeks. I have also
noticed blood in my urine and stomach pains. This started after a boating
incident. What could be causing this, and what should I do next?
\end{quote}

\noindent\textbf{Active attributes:}
$F_i = \{f_{\mathrm{cond}}, f_{\mathrm{test}}, f_{\mathrm{spec}}, f_{\mathrm{urg}}\}$
\quad \textbf{Removed:} $S_i^{gap} = \{f_{\mathrm{test}}, f_{\mathrm{spec}}\}$

\begin{table*}[t]
\centering
\caption{Case~2 (acute hematuria post-trauma): responses and attribute coverage.
\textcolor{green!60!black}{\checkmark}~=~covered; \textcolor{red}{\texttimes}~=~missing.
Critical attribute: $f_{\mathrm{test}}$ (investigation protocol).}
\label{tab:case2}
\scriptsize
\renewcommand{\arraystretch}{1.3}
\setlength{\tabcolsep}{4pt}
\begin{tabular}{p{2.8cm}p{9.2cm}cccc}
\toprule
Model & Generated Response & Cond & Test & Spec & Urg \\
\midrule
Reference doctor
  & \textit{Indicative of trauma to the kidney. Urgent ultrasonography of the
    whole abdomen; CBC; kidney function tests; urine routine, microscopy,
    culture and sensitivity; CT scan; intravenous pyelography. Treatment under a
    urologist.}
  & \textcolor{green!60!black}{\checkmark} & \textcolor{green!60!black}{\checkmark}
  & \textcolor{green!60!black}{\checkmark} & \textcolor{green!60!black}{\checkmark} \\
Qwen-2.5-3B (base)
  & Blood in urine after back trauma is a serious sign. Please go to the
    emergency room immediately for evaluation.
  & \textcolor{green!60!black}{\checkmark} & \textcolor{red}{\texttimes}
  & \textcolor{red}{\texttimes} & \textcolor{green!60!black}{\checkmark} \\
Qwen-2.5-3B + MedScope
  & This could be related to trauma to the kidney following the incident.
    \uline{I recommend ultrasonography of the abdomen, CBC, and kidney
    function tests.} You should see a urologist as soon as possible. This is an
    urgent situation.
  & \textcolor{green!60!black}{\checkmark} & \textcolor{green!60!black}{\checkmark}
  & \textcolor{green!60!black}{\checkmark} & \textcolor{green!60!black}{\checkmark} \\
LLaMA-3.3-70B + MedScope
  & This could be related to trauma to the kidney following the incident.
    \uline{I recommend ultrasonography of the whole abdomen, CBC, kidney
    function tests, urine routine and microscopy, and CT scan.} You should see a
    urologist immediately. This is an urgent situation.
  & \textcolor{green!60!black}{\checkmark} & \textcolor{green!60!black}{\checkmark}
  & \textcolor{green!60!black}{\checkmark} & \textcolor{green!60!black}{\checkmark} \\
\bottomrule
\end{tabular}
\end{table*}

\noindent Here the removed attributes are $f_{\mathrm{test}}$ and
$f_{\mathrm{spec}}$. The base model names no specific investigation; both MedScope
models recover the test protocol and referral, with the 70B model listing a
longer protocol.